\documentclass[conference]{IEEEtran}
\IEEEoverridecommandlockouts
\usepackage{cite}
\usepackage{amsmath,amssymb,amsfonts}
\usepackage{algorithmic}
\usepackage{graphicx}
\usepackage{textcomp}
\usepackage{xcolor}
\usepackage{multirow}
\usepackage{array} 
\usepackage{booktabs}
\def\BibTeX{{\rm B\kern-.05em{\sc i\kern-.025em b}\kern-.08em
    T\kern-.1667em\lower.7ex\hbox{E}\kern-.125emX}}
\begin{document}

\title{Performance Analysis of Deep Transfer Learning Models in Brain Tumor Classification

}

\author{\IEEEauthorblockN{1\textsuperscript{st} Anannya Paul}
\IEEEauthorblockA{\textit{Computer Science and Engineering} \\
\textit{Leading University}\\
Sylhet, Bangladesh \\
paulanannya72@gmail.com}
\and
\IEEEauthorblockN{2\textsuperscript{nd} Hajera Begum}
\IEEEauthorblockA{\textit{MSc Computer Science and Technology} \\
\textit{Ulster University}\\
London, United Kingdom \\
71.hajerabegum@gmail.com}
\and
\IEEEauthorblockN{3\textsuperscript{rd} Shafkat Kibria}
\IEEEauthorblockA{\textit{Computer Science and Engineering} \\
\textit{Leading University}\\
Sylhet, Bangladesh \\
shafkat@lus.ac.bd}

}

\maketitle

\begin{abstract}

Brain tumors cause many serious diseases nowadays. While implementation with convolutional neural networks and deep learning frameworks is a feasible approach for accurately managing the classification of brain tumors from magnetic resonance imaging, it requires careful preprocessing steps and specialized architectural designs. The proposed work is based on tumor classification using deep learning algorithms. For deep learning, CNN and transfer learning approaches use most of
the algorithms to achieve good classification performance from MRI images. So, we focused on a deep learning approach to create an efficient and effective transfer learning model using GoogLeNet, ResNet50, and EfficientNetB0. The objectives of the research are divided into several parts. We
started with data preparation and then used the transfer learning approach model to show good accuracy in prediction. Since Transfer Learning approaches to image classification are commonly utilized, we aim to run experiments on our dataset using three pre-trained models to discover the best-performing model that fits our dataset. We will propose our best-performing model after assessing the experimental results of the Transfer Learning method.
\end{abstract}


\section{Introduction}
Brain tumor defines the growth of abnormal cells in the brain. Cells that develop in the brain directly affect surrounding tissues, causing dangerous symptoms. In recent years, many researchers have focused on Deep Learning, the newest and most popular trend in machine learning. Nowadays, among fast-growing diseases, brain tumors are most common and have a significantly lower chance of recovery for patients if identified at a late stage. Two types of brain tumors: malignant (cancerous) and benign (non-cancerous). Regarding benign and malignant tumors, and to help doctors make the most accurate diagnoses, deep learning tools have shown progress [9]. For finding brain tumors, magnetic resonance imaging (MRI) analysis is a widely accepted approach. The crucial hurdle is detecting brain tumors [12]. To find medical issues and the right treatments, a great way is to use MRI. Therefore, in medical imaging, it’s a very important step to figure out the precise type of growth. Doctors can build the best treatment plan for patients by using MRI data to accurately classify the conditions. In our proposed model, we applied some deep learning algorithms to our dataset to classify brain tumors from MRI images. We compared GoogLeNet, ResNet50, and EfficientNetB0 with transfer learning approaches in our dataset. The dataset we got from Kaggle is also a renowned dataset.

\section{ Related Work}

The paper presented by Alqudah et al. [1] used a dataset of brain MR images for grading the tumors into three classes where a new CNN architecture was used instead of transfer learning techniques and pre-trained CNN and obtained results for the cropped lesions were 99\% accuracy, 98.52\% sensitivity, and the results for segmented lesions were 97.62\% accuracy and 97.40\% sensitivity

Madhupriya et al[2] introduced a Deep learning technique for detecting where a CNN and Probabilistic Neural Network are used to segment and detect a tumor effectively with one image dataset, Brats13, and the result is obtaining highlighting of the tumor area is white or sliced and the rest of the portions of the brain image is set to black

Miss Krishna Pathak et al[3] have mentioned the watershed algorithm and morphological operation on the output image, achieving 98\% accuracy by using CNN.

Hao Dong et al[4] have used U-NET-based deep convolutional networks to segment brain tumors with Multimodal Brain Tumor Image Segmentation (BRATS 2015) dataset, which take 220 high-grade gliomas (HGG) and 54 with lowgrade gliomas (LGG) patient scans; they used a comprehensive data augmentation technique for segmentation accuracy, and a fivefold cross-validation scheme was used for validation.

Tariq Sadad et. al[5] reviewed UNET architecture for segmenting brain tumors with ResNet50 as a backbone for achieving the best detection and ResNet50-UNet, and NASNet architecture for multi-classification for brain tumors where the NASNet model attained the highest accuracy of 99.6\%
in tumor classification.

S. Ragbu and Prof. T. Adil Lakshmi [6] have used semantic segmentation deep neural networks called UNet in brain tumor segmentation from brain MRI images where for reducing overfitting and giving a big training dataset they completed augmentation, the training dataset increased to 10 times
its initial size.

A novel separable 3D U-Net architecture has been proposed by Wei Chen et al [7] for the segmentation of brain tumors and their proposed Brats 2018 testing dataset and enhancing tumor, whole tumor, and tumor core acquired Dice scores of 0.68946,0.83893, and 0.78343, respectively.

Ahmad Saleh et al[8] used five pre-trained models to train their datasets for enhancing brain tumor classification. Among those 5 models, Xception performed better with an accuracy of 98.75\%.

Hashemzehi et. al[9] used these images to train a new hybrid paradigm that combined a convolutional neural network and a neural autoregressive distribution estimator and used 3064 T1-weighted contrast-enhanced images to test this model with three forms of brain tumors such as meningioma, glioma, and pituitary.

The benign and malignant tumor cases are accurately segmented and classified using the Alex and Google deep learning model, and two score vectors were attained after the softmax
layer by Javeria Amin et al[10].

Tanvir et. al[11] diagnosed Chest X-ray pictures for multiclass classification (COVID-19 vs. Viral Pneumonia vs. Normal) using a 2D CNN and using test datasets. They claimed a significantly good classification accuracy of 97.3\%, a sensitivity of 97.3\%, a specificity of 98.7\%, and a precision of 97.4\%.

Choudhury et. al[12] proposed a classification task that discriminates whether a brain tumor is malignant or not based on MRI images, and they achieved 96.08\% accuracy.

Jubair et. al[13] proposed using the transfer learning approach and pre-trained InceptionResNetV1 method for classifying brain MRI images with classification, and they achieved 93.95\% accuracy

\section{Proposed Work}
Here, we proposed a model, and we applied some deep learning algorithms for classification with a transfer learning approach for our dataset. Later on, we compared them based on the results. We used a dataset acquired from the publicly open Kaggle repository of Navoneel et al. The dataset
folder contains MRI data that is split into Training and Testing folders. Each folder has four subfolders. These folders have MRIs of the respective tumor classes. The training folder contains 2,870 images, and the Testing folder contains 394 images.

\subsection {Transfer Learning}\label{AA}
Transfer learning is mostly used for image classification.The power of deep learning is that it can perform with large amounts of data using transfer learning. Transfer learning uses pre-trained models, which help achieve a better result quickly. We used EfficientNetB0, GoogLeNet, and ResNet50
for transfer learning.

\begin{figure}[ht]
    \centering
    \includegraphics[width=0.5\textwidth]{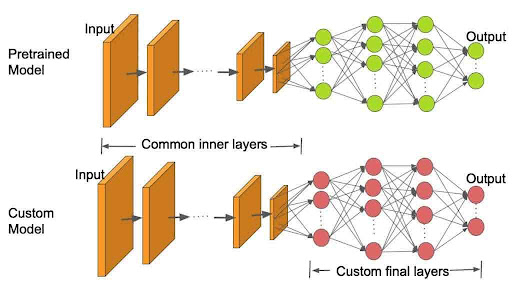}
    \caption{Transfer Learning approach}
    \label{fig:enter-training-pattern}
\end{figure}

\subsection{Model Description}

Our research with datasets adopted three pre-trained deep transfer learning models, EfficientNetB0, GoogLeNet, and ResNet-50, to classify brain tumors from MRI images. Our dataset performed well with the three pre-trained models. The models are comparable in their results with 50 epochs and
64 batch size using categorical cross entropy and adam optimizer.

After resizing, we start by appending all the images from the directories into a Python list, converting them into numpy arrays, and dividing the dataset into Training and Testing sets. In the first step of data pre-processing, we resized all the image inputs to $224 \times 224$ pixels. Then, one-hot encoding was applied to the labels after converting them into numerical values. The purpose of using one-hot encoding is that it can improve predictions as well as the classification accuracy of a model.

After that, using transfer learning approaches with the pretrained models GoogLeNet, EfficientNetB0, and ResNet50 got an accuracy of 0.92, 0.96, and 0.76, respectively, which makes
a comparison regarding result analysis for brain tumor classification tasks. For prediction, we used the argmax function, as each row from the prediction array contains four values for the respective labels, and we were able to find the index associated with the predicted outcome. We evaluated 0-Glioma Tumor, 1-No Tumor, 2-Meningioma Tumor, and 3 Pituitary Tumor and got a classification report.

\begin{figure}[ht]
    \centering
    \includegraphics[width=0.5\textwidth]{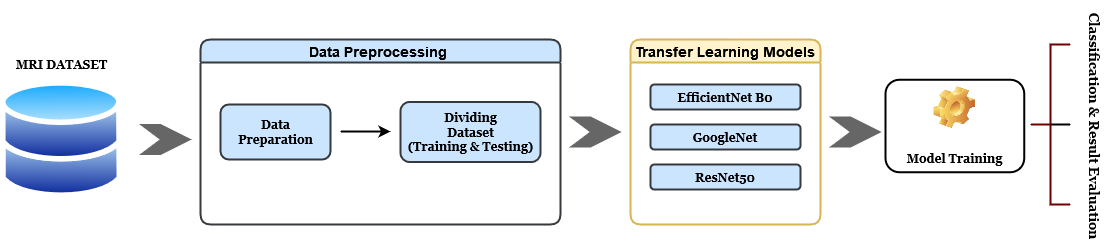}
    \caption{The Proposed Architecture of the Transfer   Learning Approach}
    \label{fig:proposed-architecture}
\end{figure}

\section{Results and Outcomes}

We achieved good accuracy from EfficientNetB0 for brain tumor classifications from MRI images. F1-score, precision, recall, and the accuracy matrix were used to compare the models’ performances. The overall acquired result is depicted in Table1. It can be seen that on the training dataset, EfficientNetB0 achieved the highest classification accuracy of 96\% compared to other models.

\begin{figure}[h]
    \centering
    \includegraphics[width=0.5\textwidth]{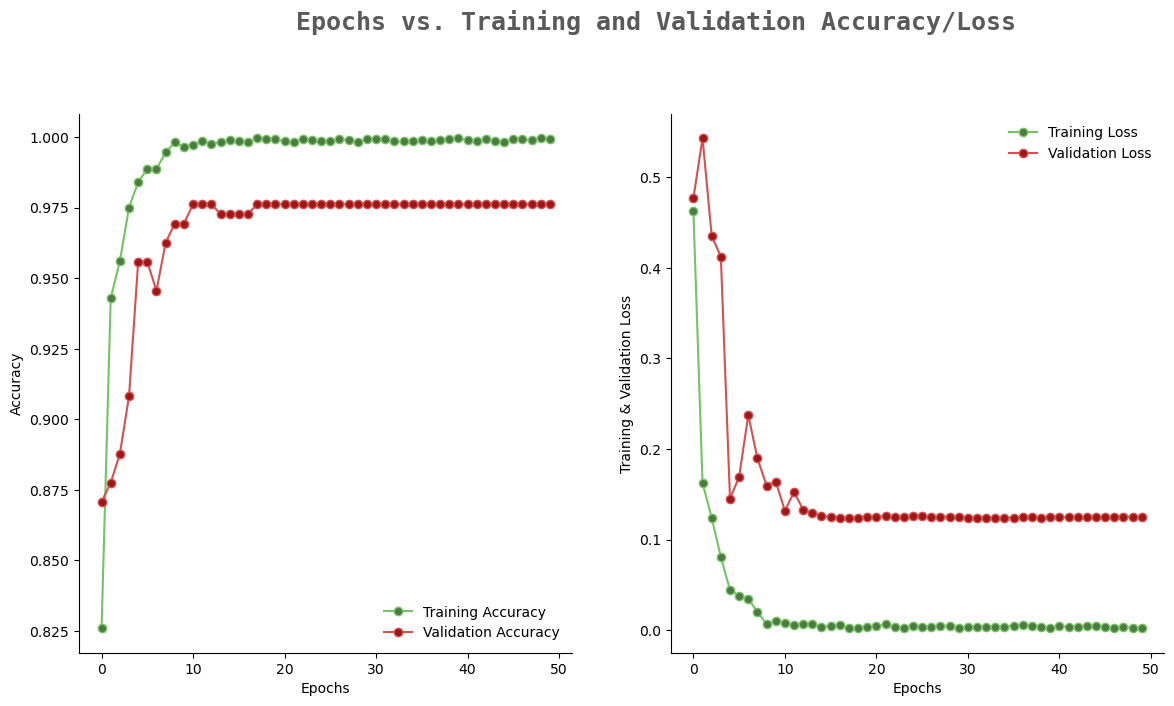}
    \caption{The training pattern of the model, which describes the accuracy and failures}
    \label{fig:enter-label}
\end{figure}

\vfill
\begin{figure}[h]
    \centering
    \includegraphics[width=0.5\textwidth]{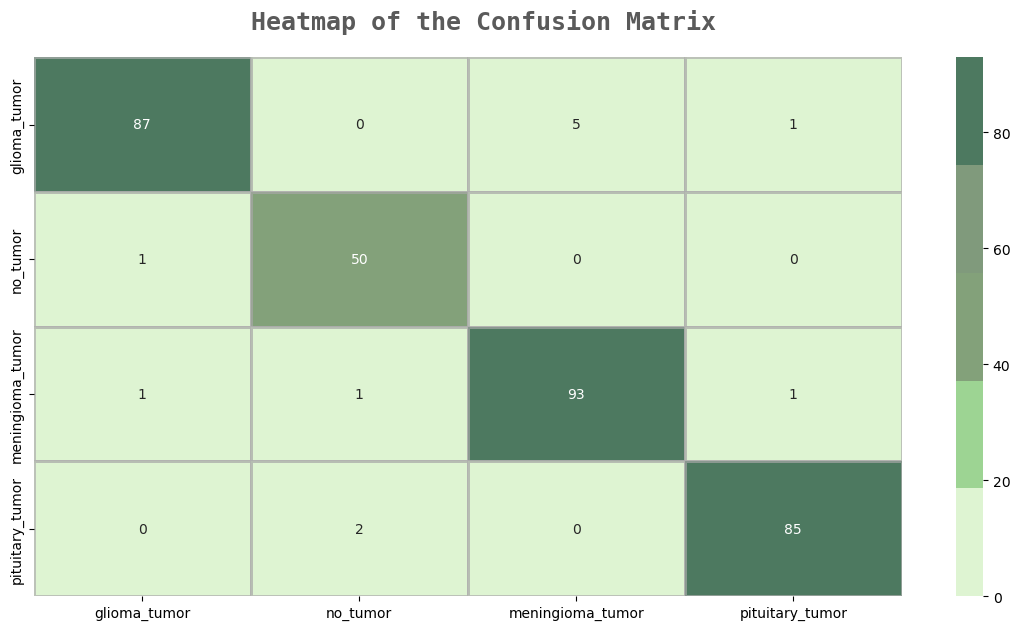}
    \caption{Confusion matrix for EfficientNetB0}
    \label{fig:enter-label1}
\end{figure}

\begin{figure}[h]
    \centering
    \includegraphics[width=0.5\textwidth]{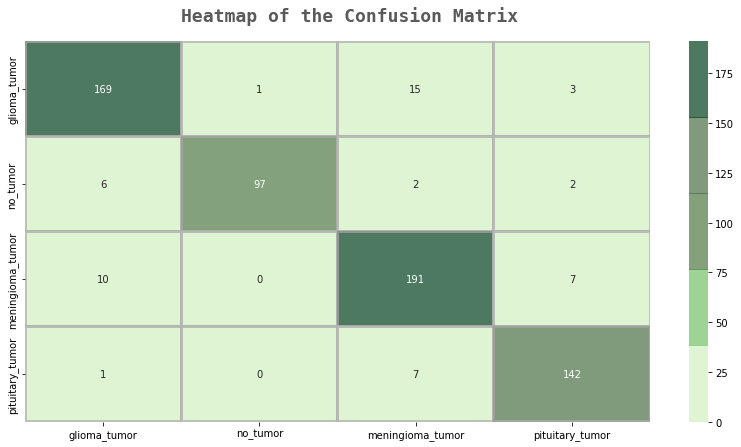}
    \caption{Confusion matrix for GoogLeNet}
    \label{fig:enter-label2}
\end{figure}

\begin{figure}[h]
    \centering
    \includegraphics[width=0.5\textwidth]{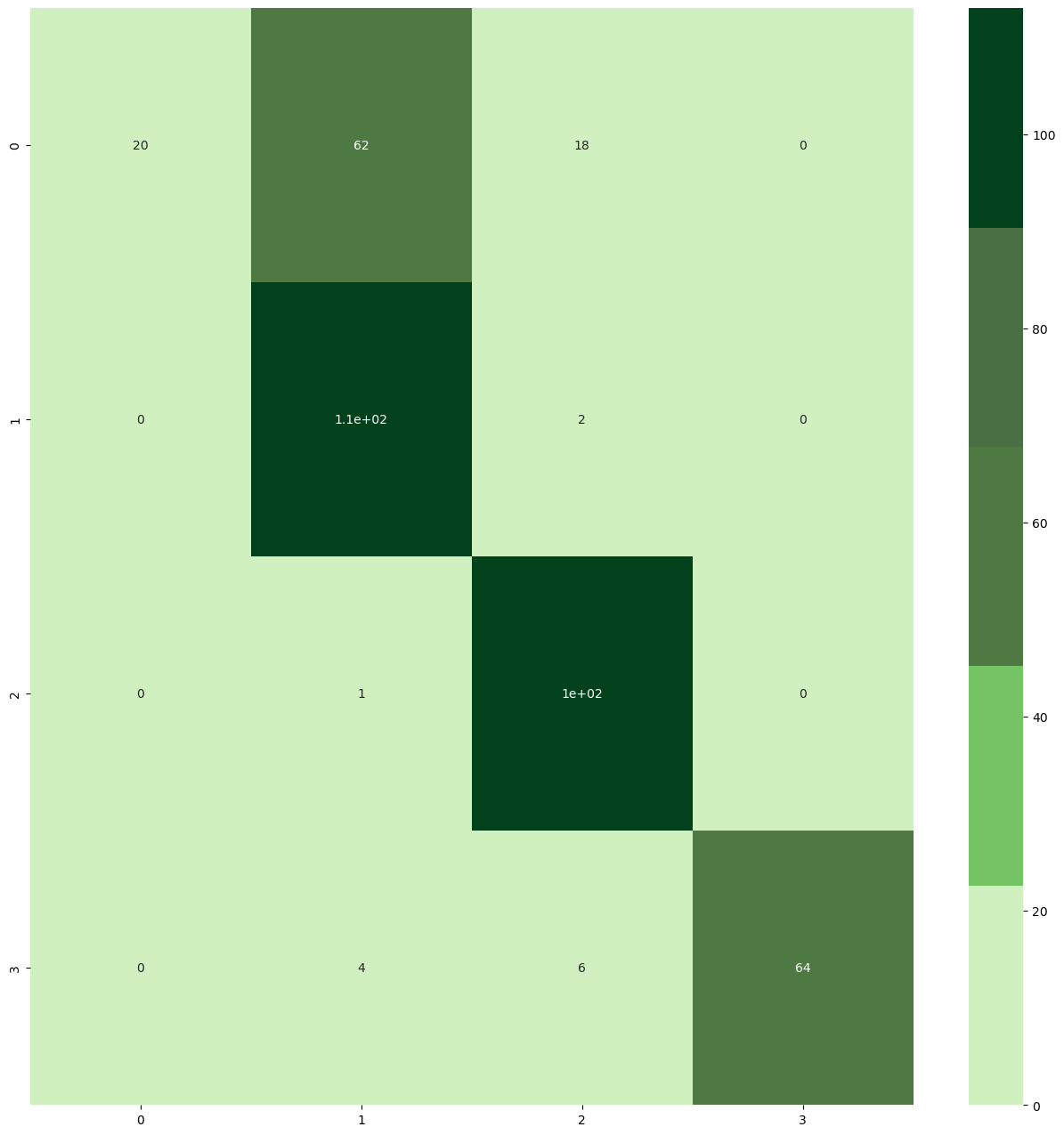}
    \caption{Confusion matrix for ResNet50}
    \label{fig:enter-label3}
\end{figure}

\vfill
\subsection*{}

To support the acquired accuracy, we have plotted the confusion matrix for each model as shown in Fig. 4, Fig. 5, and Fig. 6 to illustrate the number of counts of True Positive (TP), True Negative (TN), and False Positive and False Negative (FN).

From the given confusion matrix, it can be seen that the proposed model, EfficientNetB0, performs well on the dataset. In contrast, the other two models showed a subsequent amount of errors. This study aims to evaluate the performance of deep learning algorithms for brain tumor classifications. Three separate evaluation metrics—precision, Recall, and F1-score are used to assess the performance of the models

\begin{table*}[h]
\centering

\label{tab:model-performance}
\begin{tabular}{|m{2.2cm}|l|c|c|c|}
\hline
\textbf{Models Name} & & \textbf{precision} & \textbf{recall} & \textbf{f1-score} \\
\hline
EfficientNetB0 & Glioma Tumor & \textbf{98\%} & 94\% & \textbf{96\%} \\ \cline{2-5}
 & No Tumor & 94\% & \textbf{98\%} & \textbf{96\%} \\ \cline{2-5}
 & Meningioma Tumor & 95\% & \textbf{97\%} & \textbf{96\%} \\ \cline{2-5}
 & Pituitary Tumor & \textbf{98\%} & \textbf{98\%} & \textbf{98\% }\\ \cline{2-5}
 & accuracy & & & 96\% \\ \cline{2-5} 
 & macro avg & 93\% & 92\% & 96\% \\
\hline
GoogLeNet & Glioma Tumor & 91\% & 90\% & 90\% \\ \cline{2-5}
 & No Tumor & 99\% & 91\% & 95\% \\ \cline{2-5}
 & Meningioma Tumor & 89\% & 92\% & 90\% \\ \cline{2-5}
 & Pituitary Tumor & 92\% & 95\% & 93\% \\ \cline{2-5}
 & accuracy & & & 92\% \\ \cline{2-5} 
 & macro avg & 93\% & 92\% & 92\% \\
\hline
ResNet50 & Glioma Tumor & 1.00\% & 20\% & 33\% \\ \cline{2-5}
 & No Tumor & 80\% & 99\% & 89\% \\ \cline{2-5}
 & Meningioma Tumor & 63\% & 98\% & 77\% \\ \cline{2-5}
 & Pituitary Tumor & 1.00\% & 96\% & 93\% \\ \cline{2-5}
 & accuracy & & & 76\% \\ \cline{2-5} 
 & macro avg & 86\% & 76\% & 73\% \\
\hline
\end{tabular}
     \textbf{ \caption {The overall performance of pre-trained models}}
   \textbf{ \label{tab:sota-comparison} }

\end{table*}

\begin{table*}[h]
\centering

\begin{tabular}{|l|p{5cm}|l|}
\hline
\textbf{Study} & \textbf{Dataset} & \textbf{Model Name} \\
\hline
Dequidt et al & Glioma Tumor 1426 + Meningioma Tumor 708 + Pituitary Tumor 930 & SVM classifier 84.1\% \\
\hline
Hossam et al & Glioma Tumor 1426 + Meningioma Tumor 708 + Pituitary Tumor 930 & CNN 90.89\% \\
\hline
Afshar et al & Glioma Tumor 1426 + Meningioma Tumor 708 + Pituitary Tumor 930 & CNN 90.89\% \\
\hline
Anaraki et al & Glioma Tumor 1426 + Meningioma Tumor 708 + Pituitary Tumor 930 & GA-CNN 94.2\% \\
\hline
\textbf {Proposed Model} & Glioma Tumor 926 + Meningioma Tumor 937 + Pituitary Tumor 901 + No Tumor 500 & \textbf{EfficientNetB0 96\%} \\
\hline
\end{tabular}
   \textbf{\caption{Comparison with other state-of-the-art approaches}}
    \textbf{\label{tab:my_label} }

\end{table*}

\newpage
\section*{Conclusion}

Transfer learning with pre-trained deep learning algorithms achieves the best comparison performances from brain MRI images for classification purposes. The same dataset uses a transfer learning approach with pre-trained InceptionResNetV1 with a classification accuracy of 93.95\% [13]. Our research utilized Transfer Learning approaches to compare the performances among three deep transfer learning algorithms. We proposed a best-performance classification model after training and evaluating the performance of pre-trained models. The three models are comparable in their results with 50 epochs and 64 batch sizes. The results with a deep transfer learning-based approach and pre-trained EfficientNetB0 model obtained the highest performance scores with a classification accuracy of 96\%. It demonstrates that a model trained on limited data can generate good results based on our three algorithms. In future work, we will compare this result with the transfer learning approach and pre-trained deep learning models.

\section*{References}

[1]Alqudah, A. M., Alquraan, H., Qasmieh, I. A., Alqudah, A., \& Al-Sharu, W. (2020). Brain tumor classification using deep learning technique- comparing cropped, uncropped, and segmented lesion images of different sizes. arXiv preprint arXiv: 2001.08844.

[2]Madhupriya, G., Guru, N. M., Praveen, S., \& Nivetha, B. (2019, April). Brain tumor segmentation with deep learning technique. In 2019 3rd International Conference on Trends in Electronics and Informatics (ICOEI) (pp. 758-763). IEEE.

[3]Pathak, K., Pavthawala, M., Patel, N., Malek, D., Shah, V., \& Vaidya, B. (2019, June). Classification of brain tumors using convolutional neural networks. In 2019 3rd International Conference on Electronics, Communication and Aerospace Technology (ICECA) (pp. 128-132). IEEE.

[4]Dong, H., Yang, G., Liu, F., Mo, Y., \& Guo, Y. (2017, July). Automatic brain tumor detection and segmentation using U-Net-based fully convolutional networks. In an annual conference on medical image understanding and analysis (pp. 506-517). Springer, Cham.

[5] Sadad, T., Rehman, A., Munir, A., Saba, T., Tariq, U., Ayesha, N., \& Abbasi, R. (2021). Brain tumor detection and multi‐classification using advanced deep learning techniques. Microscopy Research and Technique, 84(6), 1296-1308.

[6]Raghu, S., \& Lakshmi, T. A. (2022). Brain Tumor Detection Based on MRI Image Segmentation Using U-Net. Annals of the Romanian Society for Cell Biology, 26(01), 579-594.

[7]Chen, W., Liu, B., Peng, S., Sun, J., \& Qiao, X. (2018, September). S3D-UNet: separable 3D U-Net for brain tumor segmentation. In International MICCAI Brain Lesion Workshop (pp. 358-368). Springer, Cham.

[8]A. Saleh, R. Sukaik and S. S. Abu-Naser, "Brain Tumor Classification Using Deep Learning," 2020 International Conference on Assistive and Rehabilitation Technologies (iCareTech), 2020, pp. 131-136, doi: 10.1109/iCareTech49914.2020.00032.

[9]Hashemzehi, R., Mahdavi, S. J. S., Kheirabadi, M., \& Kamel, S. R. (2020). Detection of brain tumors from MRI images based on deep learning using hybrid models CNN and NADE. biocybernetics and biomedical engineering, 40(3), 1225-1232.

[10]Jahanavi, M. S., \& Kurup, S. (2016, May). A novel approach to detect brain tumors in MRI images using the hybrid technique with SVM classifiers. In 2016 IEEE International Conference on Recent Trends in Electronics, Information \& Communication Technology (RTEICT) (pp. 546-549). IEEE.

[11]Ahmed, I., Chowdhury, T. E., Routh, B. B., Tasmiya, N., Sakib, S., \& Chowdhury, A. A. (2022, October). Performance Analysis of Machine Learning Algorithms in Chronic Kidney Disease Prediction. In 2022 IEEE 13th Annual Information Technology, Electronics and Mobile Communication Conference (IEMCON) (pp. 0417-0423). IEEE.

[12]Deepak, S., \& Ameer, P. M. (2019). Brain tumor classification using deep CNN features via transfer learning. Computers in biology and medicine, 111, 103345.

[13] Navoneel et al (2020). Brain Tumor Classifications (MRI). Kaggle.

\end{document}